\documentclass[10pt,twocolumn,letterpaper]{article}

\usepackage[pagenumbers]{cvpr} 

\usepackage{colortbl}
\usepackage{tabularx}
\usepackage{multirow}
\definecolor{tablegroupgray}{RGB}{238,238,238}

\makeatletter
\@ifpackageloaded{lineno}{%
    \IfFormatAtLeastTF{2025-06-01}{%
        \RemoveFromHook{build/column/before}[lineno]
        \AddToHook{build/column/after}[waim-lineno]{%
            \setbox\@outputbox\vbox{%
                \boxmaxdepth\@maxdepth
                \protected@write\@auxout{}{%
                    \string\def\string\@LN@column{\if@firstcolumn1\else2\fi}%
                }%
                \box\@outputbox
            }%
        }%
    }{}%
}{}
\makeatother

\newcommand{\reservedgraphic}[2]{%
    \IfFileExists{figures/#1.png}{%
        \includegraphics[width=#2]{figures/#1.png}%
    }{%
        \fbox{Missing figure}%
    }%
}

\definecolor{cvprblue}{rgb}{0.21,0.49,0.74}
\usepackage[pagebackref,breaklinks,colorlinks,allcolors=cvprblue]{hyperref}

\def\confName{CVPR}
\def\confYear{2027}

\title{WAIM: Scaling Cross-Embodiment Manipulation\\ with World Action Image Models}

\author{%
    Xuan Lv\textsuperscript{1}\quad Yuhang Huang\textsuperscript{1}\quad
    Junyan Xu\textsuperscript{1}\quad Yijie Tang\textsuperscript{1}\quad Zhiyuan Yu\textsuperscript{2}\\
    Zhinan Yu\textsuperscript{1}\quad Shilong Zou\textsuperscript{3}\quad
    Jiazhao Zhang\textsuperscript{4}\quad Xinwang Liu\textsuperscript{1}\quad Wei Chen\textsuperscript{1}\\
    Renjiao Yi\textsuperscript{1}\quad Chenyang Zhu\textsuperscript{1}\quad
    Ruizhen Hu\textsuperscript{5}\quad Kai Xu\textsuperscript{6}\\[4pt]
    {\normalsize \textsuperscript{1}National University of Defense Technology\qquad
    \textsuperscript{2}Wuhan University}\\
    {\normalsize \textsuperscript{3}Beijing Humanoid Robot Innovation Center\qquad
    \textsuperscript{4}CFCS, Peking University}\\
    {\normalsize \textsuperscript{5}Shenzhen University\qquad
    \textsuperscript{6}Institute of AI for Industries, Chinese Academy of Sciences}%
}

\makeatletter
\g@addto@macro\@maketitle{%
    \begin{center}
        \includegraphics[width=\textwidth]{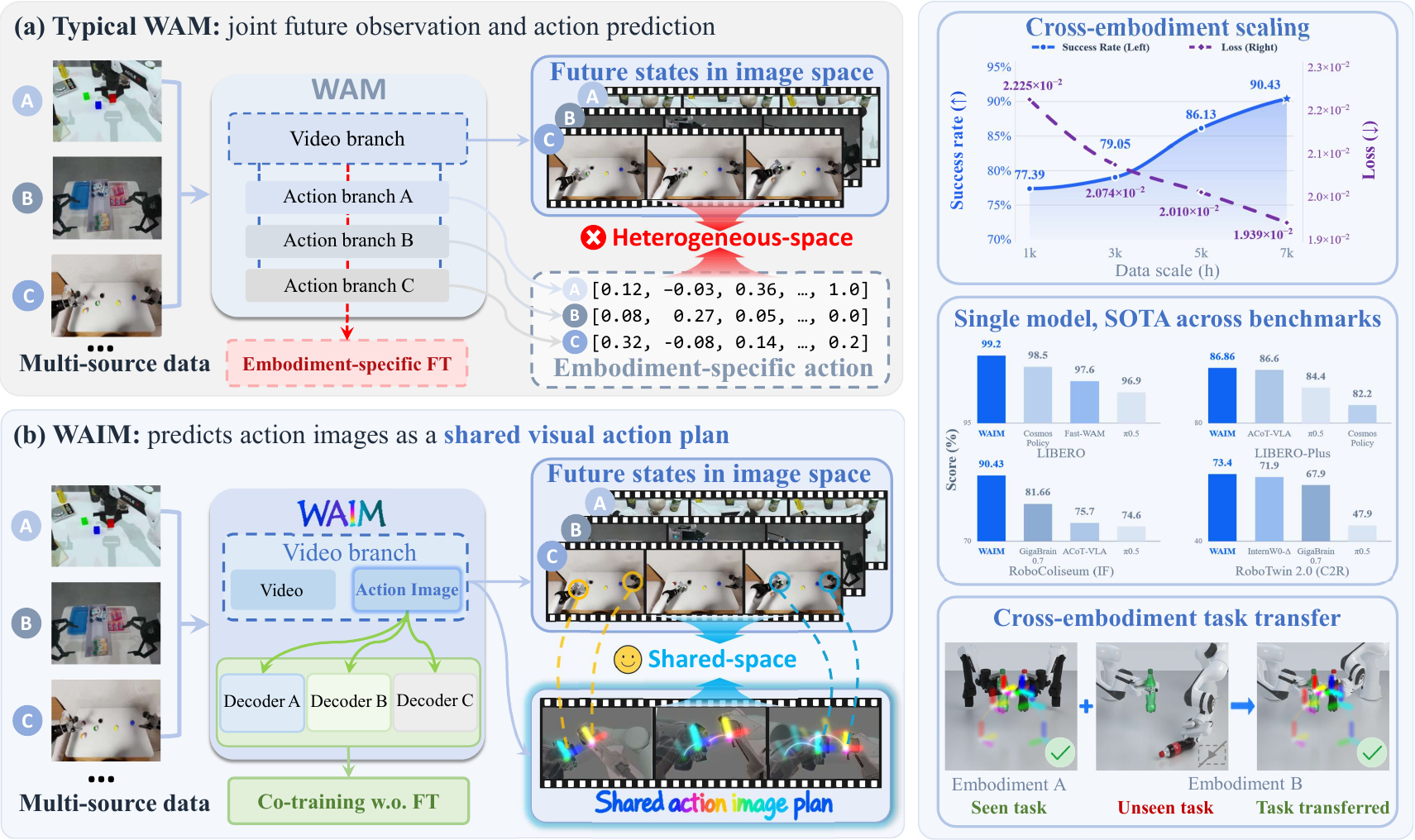}
        \captionof{figure}{Illustration of WAIM. Unlike conventional WAMs, which predict future observations and embodiment-specific numerical actions in separate spaces, WAIM predicts action images as a shared visual plan, aligning action prediction with visual observation prediction. This alignment enables WAIM to scale across embodiments, achieve state-of-the-art performance across multiple benchmarks with a single model, and transfer skills across embodiments.}
        \label{fig:teaser}
    \end{center}
    \vspace{6pt}
}
\makeatother

\begin{document}
\maketitle
\begin{abstract}
Learning from experience collected across embodiments can improve manipulation capabilities and reduce the need to demonstrate every skill on each platform. Video-based World Action Models (WAMs) pursue this goal through joint observation and action prediction, with action representations shaping both cross-robot knowledge sharing and the use of pretrained video priors. We present World Action Image Models (WAIM), which render end-effector poses and gripper states as action-image sequences. A consistent rendering convention provides a common motion target across embodiments, while placing motion in the same visual domain as future observations provides a route for applying pretrained dynamics priors. WAIM jointly predicts action images and future RGB observations with a pretrained video diffusion backbone. Within a jointly trained Mixture-of-Transformers architecture, lightweight embodiment-specific decoders read shared visual features to generate numerical actions. WAIM benefits from additional cross-embodiment demonstrations with target-embodiment action-labeled data held fixed, and transfers skills to target-robot tasks demonstrated only by other robots. Trained on around 7,000 hours of cross-embodiment demonstrations, a single model achieves state-of-the-art performance on LIBERO, LIBERO-Plus, RoboTwin 2.0, and RoboColiseum without benchmark-specific post-training. Across three real-world tasks on Franka and AgiBot G2, one jointly trained WAIM model outperforms the separately trained $\pi_{0.5}$ by 10.84 percentage points in average success rate.
\end{abstract}
\section{Introduction}
\label{sec:intro}

Scaling robot learning across embodiments offers a way to improve manipulation capabilities using experience collected on different robots, reducing the need to demonstrate every skill separately on each platform. Vision-Language-Action models and generalist policies pursue this goal through standardized action interfaces and shared networks with embodiment-specific adaptation~\citep{oxe,openvla,pi0,octo,rdt,hpt,crossformer}. These approaches demonstrate that knowledge can be shared despite differences in robot hardware and control conventions. Video-based World Action Models (WAMs) bring pretrained video priors to this setting by jointly predicting future observations and actions~\citep{dreamzero,cosmos,gigaworld}. This raises a representation question: \emph{what action representation allows WAMs to unify heterogeneous robot experience and use pretrained video dynamics to turn increasing cross-embodiment data into better manipulation and skill transfer}?

For video-based WAMs, the choice of action representation affects both how motion knowledge is shared across robots and how pretrained video models are adapted to predict motion alongside future visual observations. Robot-specific numerical actions differ in dimensionality and control conventions. Standardized end-effector vectors provide a common action format across manipulators, with dataset-specific normalization~\citep{oxe}, while latent actions learned from video transitions offer a data-driven abstraction of motion~\citep{lapa}. However, these representations do not inherently provide an explicit spatial correspondence between motion and the observed scene. Recent visual-action approaches represent motion or robot configurations as images and model them alongside RGB observations~\citep{actionimages,spatialvam,flowwam,dream4act}. Building on these approaches, we study how visual action representations can combine shared motion semantics with pretrained video prediction to support cross-embodiment scaling.

We investigate end-effector motion as a shared visual prediction target for cross-embodiment WAMs. End-effector poses and gripper states describe quantities with common physical meaning across manipulators, while each robot retains its own mapping from these quantities to numerical actions. We render these quantities in camera views as \emph{action images}, using a consistent convention so that demonstrations from different embodiments can supervise a common motion prediction task. These images provide explicit spatial cues relative to the observed scene, and matching their timestamps to future RGB observations establishes temporal correspondence. Representing motion in this form also places action-image prediction in the same visual domain as future-observation prediction, allowing both sequences to be modeled through a pretrained video model’s visual generation process. This provides a route for applying pretrained dynamics priors to action-image prediction. We hypothesize that combining a common motion representation across embodiments with this use of pretrained video dynamics helps WAMs learn transferable motion knowledge more effectively as heterogeneous robot data grows.

We introduce \textbf{World Action Image Models (WAIM)}, which combine shared action-image prediction with embodiment-specific execution (Figure~\ref{fig:teaser}). WAIM renders end-effector pose sequences and gripper states using a common convention across robots, with action-image frames temporally matched to future RGB observations. Both sequences use a common visual encoder and are jointly predicted by a video diffusion backbone initialized from a pretrained video model. Within a Mixture-of-Transformers architecture, a lightweight action decoder for each embodiment reads the shared visual features to predict numerical actions in that robot's control space. The shared video branch and all decoders are trained jointly: demonstrations from different embodiments supervise the common visual prediction task, while numerical-action labels supervise the corresponding embodiment-specific decoders.

We evaluate WAIM through controlled representation comparisons, cross-embodiment data scaling, and held-out task--embodiment transfer. Representation comparisons examine the role of visual structure by contrasting action images with numerical targets derived from the same end-effector pose and gripper-state annotations. The scaling study holds target-embodiment training data fixed while increasing demonstrations from other embodiments. For task transfer, we exclude demonstrations of selected tasks from the target robot while retaining demonstrations from other robots. We train on around 7,000 hours of cross-embodiment demonstrations and evaluate a single jointly trained model on LIBERO, LIBERO-Plus, RoboTwin 2.0, and RoboColiseum, and assess the same three real-world manipulation tasks on Franka and AgiBot G2 embodiments. Together, these evaluations examine how action-image prediction supports cross-embodiment data utilization, skill transfer, and executable manipulation.

Our contributions are threefold:
\begin{itemize}
    \item We study action images as a common motion prediction target across embodiments and a visual prediction target compatible with pretrained video models, connecting cross-embodiment data sharing with video-based motion prediction.
    \item We introduce WAIM, which jointly predicts future RGB observations and action-image sequences with a pretrained video backbone, and uses embodiment-specific action decoders to generate numerical actions from shared visual features.
    \item We demonstrate that a single WAIM model benefits from cross-embodiment data scaling, transfers skills across embodiments, and achieves state-of-the-art performance on four simulation benchmarks without benchmark-specific post-training. Across three real-world tasks on Franka and AgiBot G2, it outperforms the separately trained $\pi_{0.5}$ by 10.84 percentage points in average success rate.
\end{itemize}
\section{Related Work}
\label{sec:related}

\noindent\textbf{World Action Models.}
Video-based World Action Models (WAMs) couple future-observation prediction
with robot action generation, using pretrained video models to support
manipulation planning and control~\citep{dreamzero,cosmos,gigaworld,lingbotva}.
Future observations describe how the scene evolves under robot interaction,
while action outputs connect visual prediction to executable control. The
action representation therefore influences how pretrained visual dynamics
are used for motion prediction. In WAMs that predict numerical actions
alongside future observations, joint modeling connects the two tasks but does
not necessarily express motion itself as a visual prediction target. WAIM
makes end-effector motion an explicit action-image target predicted alongside
future RGB observations through a common visual generation process.

\noindent\textbf{Visual Action Representations.}
Recent methods represent robot actions as visual signals that video models can
predict. The Action Images framework renders actions as pixel-grounded action
videos and uses video generation for policy learning~\citep{actionimages}.
SpatialVAM jointly predicts RGB observations and spatial heatmaps~\citep{spatialvam}.
FlowWAM uses optical-flow sequences as a visual action representation~\citep{flowwam},
while Dream4ACT renders target joint configurations into action views and
recovers joint targets through kinematic optimization~\citep{dream4act}. These
approaches differ in the quantities they encode and how their predictions are
converted into executable actions. WAIM uses consistently rendered end-effector
poses and gripper states to study how a common visual motion target supports
cross-embodiment data utilization.

\noindent\textbf{Cross-Embodiment Learning and Scaling.}
Cross-embodiment learning pools demonstrations from robots with different
kinematics and control conventions. Octo learns a generalist policy that can be
finetuned to new robots~\citep{octo}, while RDT-1B introduces a physically
interpretable unified numerical action space and finetunes on bimanual
data~\citep{rdt}. HPT combines embodiment-specific stems and heads with a
shared trunk~\citep{hpt}. CrossFormer uses a single set of weights to control
diverse robots without per-embodiment finetuning~\citep{crossformer}. Latent
action pretraining offers another route by learning action abstractions from
video transitions~\citep{lapa}. WAIM studies cross-embodiment scaling and task
transfer through a shared visual motion prediction target.

\section{Method}
\label{sec:method}

\begin{figure*}[t]
    \centering
    \includegraphics[width=\textwidth]{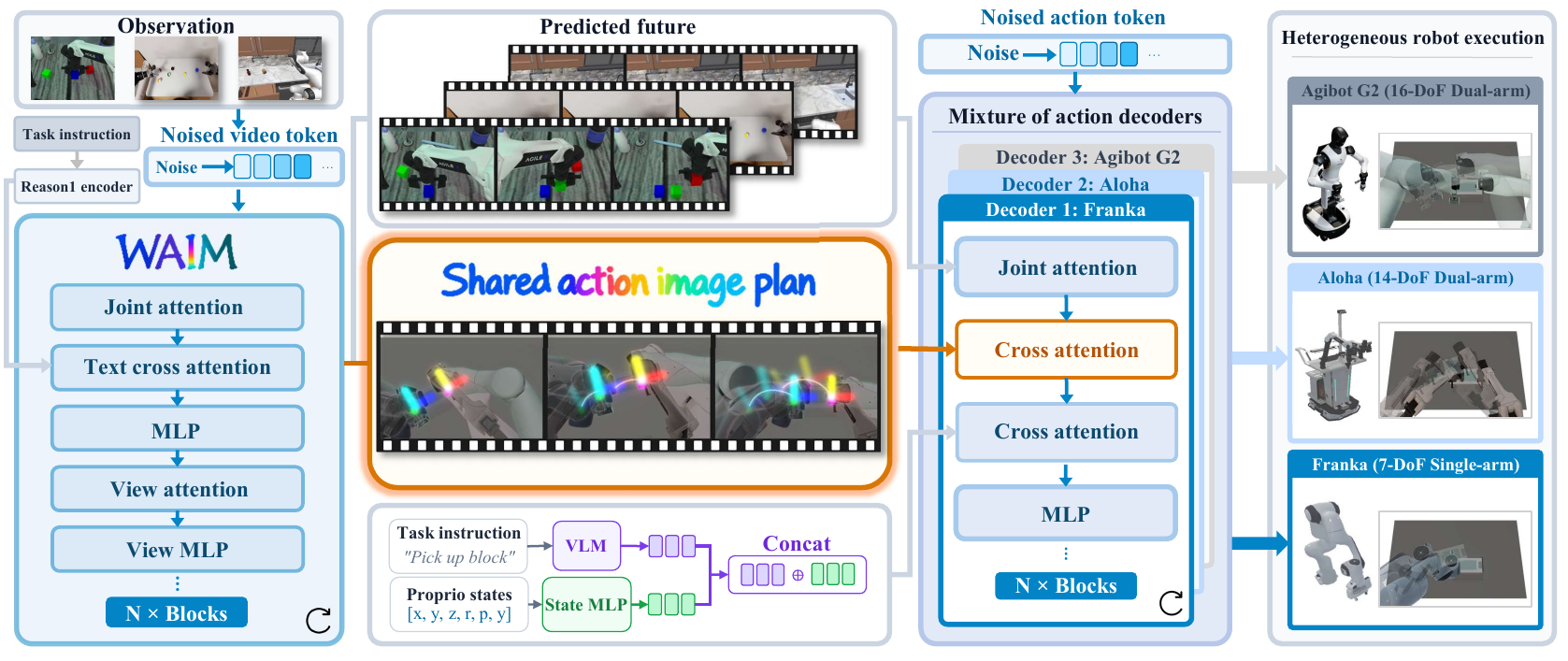}
    \caption{Overview of WAIM. A shared video branch jointly predicts future RGB
    observation sequences and action-image sequences representing end-effector
    trajectories and gripper states. Each embodiment has its own action decoder
    that reads shared visual features together with language and proprioceptive
    conditions to predict embodiment-specific numerical actions.}\vspace{-10pt}
    \label{fig:architecture}
\end{figure*}

WAIM connects future visual observation prediction with embodiment-specific
action generation through a shared action-image representation
(Figure~\ref{fig:architecture}).

\subsection{Problem Formulation}
\label{sec:method:formulation}

We consider a set of robot embodiments $\mathcal{B}$. At time $t$, the policy
receives multi-view RGB observations $\mathbf{o}_t$, a language instruction
$\ell$, proprioceptive states $\mathbf{s}_t^{(b)}$, and the embodiment identity
$b\in\mathcal{B}$. It predicts a chunk of $K$ consecutive numerical actions,
$\hat{\mathbf{a}}_{t:t+K-1}^{(b)}$, supervised by
$\mathbf{a}_{t:t+K-1}^{(b)}$. State dimensions and semantics, as well as action
dimensions and control conventions, may differ across embodiments.

Following joint video--action modeling~\citep{dreamzero}, the video branch
predicts future observations $\mathbf{o}^{+}$ together with an action-image
plan $\mathbf{A}$, an RGB sequence rendered from end-effector poses and gripper
states under a common convention. The decoder selected by $b$ uses shared
visual features to generate numerical actions in the corresponding control space.

\subsection{Action Image Representation}
\label{sec:method:actimg}

\noindent\textbf{End-effector pose rendering.}
We construct action images from the time-indexed end-effector poses and gripper
states recorded in demonstrations. At each timestamp, a separate RGB canvas is
initialized with a black background for each camera view. Following the
end-effector frame convention of each dataset, we render a colored coordinate-frame
\emph{gizmo} anchored at a fingertip reference point, with an offset from the
recorded pose where required. Its center is projected into the corresponding
observation image plane using the camera model at the output resolution.

Only the center undergoes perspective projection. The three local axis
directions are transformed into camera coordinates, and their image-plane
components are drawn from the projected center using a common scale determined
by the center's depth. This \emph{depth-dependent scaling} provides a
size-based depth cue while avoiding excessive stretching caused by independently
projecting the axis endpoints. The axes are rasterized as Gaussian line
segments, providing \emph{Gaussian smoothing} of the rendered lines. Colors
distinguish axis directions and, for bimanual robots, the two arms. Their
projected directions convey orientation and need not remain orthogonal in the
image plane.

\noindent\textbf{Gripper state and temporal structure.}
We encode normalized gripper closedness through \emph{gripper tint}: the
minimum intensity of an arm-specific background color channel is raised
according to the gripper state. The cues included in each image depend on the
view configuration. External views render gizmos whose centers are valid for
projection and can additionally include gripper tint. In wrist-view
configurations across datasets, pose gizmos are omitted, and only the
corresponding gripper state is encoded through background tint.

Each frame for view $v$ is
$\mathbf{A}_\tau^{(v)}\in\mathbb{R}^{H\times W\times3}$.
Stacking $T$ frames yields
$\mathbf{A}^{(v)}\in\mathbb{R}^{T\times H\times W\times3}$.
We predict $T=32$ consecutive future action-image frames, whereas future RGB
observations are sampled at an interval of eight frames. The $K$ consecutive
numerical actions are temporally aligned with the action-image sequence.
Motion is represented by the progression of these per-frame state renderings,
rather than by directly rasterizing numerical actions.

\noindent\textbf{Shared planning semantics.}
The common rendering convention gives end-effector motion and gripper state
consistent semantics across embodiments, allowing heterogeneous demonstrations
to supervise the same prediction task. Rendered pixels still depend on the
trajectory and camera geometry.

\subsection{Mixture-of-Transformers Architecture}
\label{sec:method:arch}

We initialize the shared video diffusion branch from
PAIWorld~\citep{paiworld}, whose 3D-consistent visual representations motivate
its use for multi-view prediction. A Mixture-of-Transformers (MoT) architecture
couples this branch with embodiment-specific action decoders through joint
attention, while each module retains its own parameters.

\noindent\textbf{Video branch.}
A shared frozen VAE encodes future RGB observations and action images into
latent sequences, which the video branch jointly denoises under a rectified-flow
objective conditioned on the current observations and instruction. A Reason1~\citep{azzolini2025cosmos}
encoder provides language features through text cross-attention. We retain
PAIWorld's View Attention and View MLP modules for multi-view feature processing.

\noindent\textbf{Embodiment-specific action decoders.}
WAIM maintains a separate action decoder $D_b$ for each embodiment
$b\in\mathcal{B}$, with matching output dimensions and control conventions.
Each decoder learns a velocity field over noised action tokens with a
flow-matching objective, conditioned on shared visual features, language
features, and proprioceptive states. Gemma 3~\citep{gemma3} serves as the
vision-language model (VLM) in the conditioning pathway. During training,
VLM features are randomly dropped with probability 0.5 to reduce reliance
on language instructions.

Each decoder block comprises joint attention, two cross-attention layers,
and an MLP. The blocks correspond to video-backbone blocks and retain their
own query, key, and value projections. Joint attention allows action tokens
to read shared visual tokens, while video tokens do not attend to action
tokens. The first cross-attention layer reads action-image features. The
second reads concatenated language and state features: the instruction is
encoded through the VLM pathway, and $\mathbf{s}_t^{(b)}$ is embedded by a
state MLP.

\begin{figure}[!ht]
    \centering
    \includegraphics[width=0.85\columnwidth]{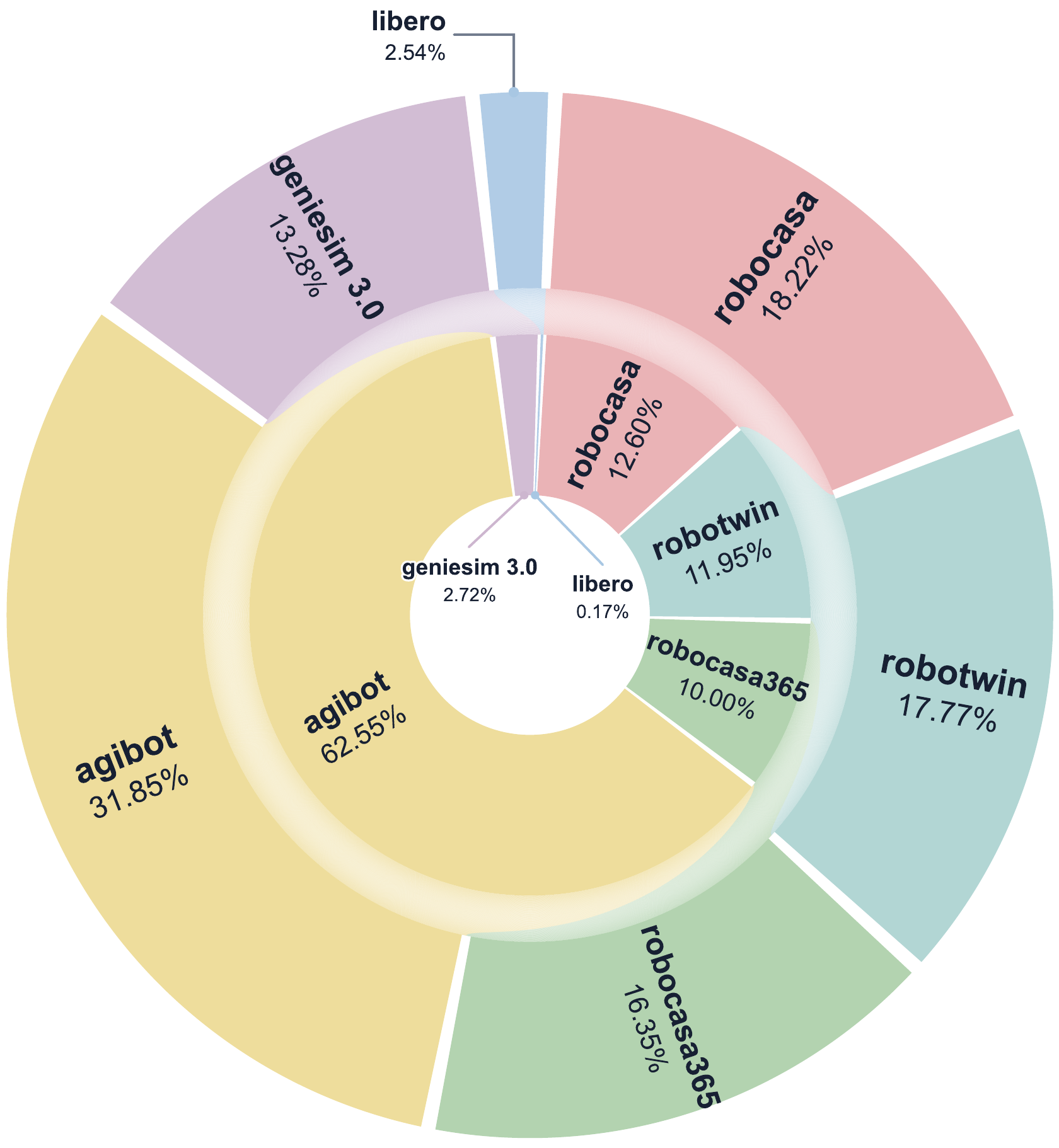}
    \caption{Cross-embodiment training data mixture for WAIM. The inner ring shows the relative sizes of the original data sources, while the outer ring shows the actual sampling proportions used during training after data balancing.}\vspace{-10pt}
    \label{fig:training_data}
\end{figure}
\subsection{Training}
\label{sec:method:train}

\noindent\textbf{Joint training objective.}
We jointly train the shared video branch and embodiment-specific decoders
in one run, including an initial 30,000-iteration warm-up of the video branch.
Each training example provides supervision for RGB and action-image prediction,
while its numerical action labels supervise the corresponding embodiment-specific
decoder. The combined objective is
\begin{equation}
    \mathcal{L}_{\text{joint}}
    = \mathcal{L}_{\text{rgb}}
    + \lambda_{\text{plan}}\mathcal{L}_{\text{plan}}
    + \lambda_{\text{action}}\mathcal{L}_{\text{action}}^{(b)}.
    \label{eq:joint_objective}
\end{equation}
Here, $\mathcal{L}_{\text{rgb}}$ and $\mathcal{L}_{\text{plan}}$ are rectified-flow
losses on future-observation and action-image latents, respectively.
$\mathcal{L}_{\text{action}}^{(b)}$ is the flow-matching loss on the velocity field
predicted for embodiment $b$'s noised action tokens. We set
$\lambda_{\text{plan}}=1$ and $\lambda_{\text{action}}=10$. Optimization settings
and data-mixture details are provided in the supplementary material.

\begin{table*}[!t]
    \centering
    \caption{Success rates (\%) on LIBERO and LIBERO-Plus.
    Baseline results are reported as published; evaluation protocols
    may differ. Dashes indicate unavailable results.}
    \label{tab:libero}
    \label{tab:liberoplus}

    \begingroup
    \scriptsize
    \setlength{\tabcolsep}{1.5pt}
    \renewcommand{\arraystretch}{1.10}

    \begin{tabular*}{\textwidth}
        {@{\extracolsep{\fill}}l*{13}{c}@{}}
        \toprule

        & \multicolumn{5}{c}{\textbf{LIBERO}}
        & \multicolumn{8}{c}{\textbf{LIBERO-Plus}} \\

        \cmidrule(lr){2-6}
        \cmidrule(lr){7-14}

        \textbf{Method}
        & \textbf{Spatial}
        & \textbf{Object}
        & \textbf{Goal}
        & \textbf{Long}
        & \textbf{Avg.}
        & \textbf{Camera}
        & \textbf{Robot}
        & \textbf{Language}
        & \textbf{Light}
        & \textbf{Background}
        & \textbf{Noise}
        & \textbf{Layout}
        & \textbf{Avg.} \\

        \midrule
        \rowcolor{tablegroupgray}
        \multicolumn{14}{c}{
            \textit{Vision-Language-Action Models (VLA)}
        } \\

        CoT-VLA~\citep{cotvla}
        & 87.5 & 91.6 & 87.6 & 69.0 & 81.1
        & -- & -- & -- & -- & -- & -- & -- & -- \\

        ThinkAct~\citep{thinkact}
        & 88.3 & 91.4 & 87.1 & 70.9 & 84.4
        & -- & -- & -- & -- & -- & -- & -- & -- \\

        SmolVLA~\citep{smolvla}
        & 93.0 & 94.0 & 91.0 & 77.0 & 88.8
        & -- & -- & -- & -- & -- & -- & -- & -- \\

        FLOWER~\citep{flower}
        & 97.1 & 96.7 & 95.6 & 93.5 & 95.7
        & -- & -- & -- & -- & -- & -- & -- & -- \\

        GR00T-N1~\citep{grootn1}
        & 94.4 & 97.6 & 93.0 & 90.6 & 93.9
        & -- & -- & -- & -- & -- & -- & -- & -- \\

        DD-VLA~\citep{ddvla}
        & 97.2 & 98.6 & 97.4 & 92.0 & 96.3
        & -- & -- & -- & -- & -- & -- & -- & -- \\

        X-VLA~\citep{xvla}
        & 98.2 & 98.6 & 97.8 & 97.6 & 98.1
        & -- & -- & -- & -- & -- & -- & -- & -- \\

        UniVLA~\citep{univla}
        & 95.4 & 98.8 & 93.6 & 94.0 & 95.4
        & -- & -- & -- & -- & -- & -- & -- & -- \\

        \addlinespace[2pt]

        $\pi_0$~\citep{pi0}
        & 96.8 & 98.8 & 95.8 & 85.2 & 94.2
        & 13.8 & 6.0 & 58.8 & 85.0 & 81.4 & 79.0 & 68.9 & 53.6 \\

        $\pi_0$-FAST~\citep{fast}
        & 96.4 & 96.8 & 88.6 & 60.2 & 85.5
        & 65.1 & 21.6 & 61.0 & 73.2 & 73.2 & 74.4 & 68.8 & 61.6 \\

        $\pi_{0.5}$~\citep{pi05}
        & 98.8 & 98.2 & 98.0 & 92.4 & 96.9
        & 78.4 & 73.6 & 80.8 & 96.2 & 94.1 & 89.0 & 84.5 & 84.4 \\

        OpenVLA-OFT~\citep{openvlaoft}
        & 97.6 & 98.4 & 97.9 & 94.5 & 97.1
        & 56.4 & 31.9 & 79.5 & 88.7 & 93.3 & 75.8 & 74.2 & 69.6 \\

        \addlinespace[2pt]

        StarVLA~\citep{starvla}
        & -- & -- & -- & -- & --
        & 52.5 & 49.8 & 88.5 & 95.7 & 95.7 & 73.0 & 76.9 & 74.1 \\

        ABot-M0~\citep{abotm0}
        & -- & -- & -- & -- & --
        & 60.4 & 67.9 & 86.4 & 96.2 & 91.6 & 86.4 & 82.6 & 80.5 \\

        ACoT-VLA~\citep{acotvla}
        & -- & -- & -- & -- & --
        & 72.6 & 82.6 & 87.5 & 97.7 & 96.5 & 87.8
        & \textbf{88.1} & 86.6 \\

        VLAct~\citep{vlact}
        & -- & -- & -- & -- & --
        & 73.9 & 68.4 & 85.1 & 96.7 & 96.7 & 86.0 & 83.3 & 82.6 \\

        InternVLA-A1.5~\citep{internvla}
        & -- & -- & -- & -- & --
        & 83.1 & 55.1 & 86.9 & 96.4
        & \textbf{98.2} & \textbf{95.6} & 85.2 & 84.8 \\

        \midrule
        \rowcolor{tablegroupgray}
        \multicolumn{14}{c}{
            \textit{World Action Models (WAM)}
        } \\

        Motus~\citep{motus}
        & 96.8 & 99.8 & 96.6 & 97.6 & 97.7
        & -- & -- & -- & -- & -- & -- & -- & -- \\

        LingBot-VA~\citep{lingbotva}
        & 98.5 & 99.6 & 97.2 & \textbf{98.5} & 98.5
        & -- & -- & -- & -- & -- & -- & -- & -- \\

        \addlinespace[2pt]

        Fast-WAM~\citep{fastwam}
        & 98.2 & \textbf{100.0} & 97.0 & 95.2 & 97.6
        & 16.4 & 44.5 & 68.9 & 78.2 & 53.7 & 37.7 & 60.7 & 51.5 \\

        Cosmos-Policy~\citep{cosmos}
        & 98.1 & \textbf{100.0} & 98.2 & 97.6 & 98.5
        & 75.8 & 63.3 & 81.7 & 96.5 & 89.9 & 92.7 & 82.2 & 82.2 \\

        \addlinespace[2pt]

        OpenWAM-$\alpha$~\citep{openwam}
        & -- & -- & -- & -- & --
        & 33.8 & 76.1 & 88.0 & 97.0 & 87.1 & 39.8 & 77.5 & 69.2 \\

        Faster-WAM~\citep{fasterwam}
        & -- & -- & -- & -- & --
        & 67.9 & 49.0 & \textbf{92.1} & 94.3
        & 57.0 & 82.3 & 82.7 & 75.0 \\

        JEPA-WAM~\citep{jepawam}
        & -- & -- & -- & -- & --
        & 79.2 & 59.2 & 68.2 & 93.3 & 94.6 & 83.6 & 76.1 & 79.2 \\

        ImageWAM~\citep{imagewam}
        & -- & -- & -- & -- & --
        & 80.8 & 50.3 & 91.4 & \textbf{98.1}
        & 85.5 & 93.8 & 80.5 & 83.1 \\

        ABot-M0.5~\citep{abotm05}
        & -- & -- & -- & -- & --
        & 70.5 & \textbf{87.4} & 88.6 & 94.0
        & 89.7 & 75.5 & 85.2 & 83.4 \\

        \midrule
        \textbf{WAIM (ours)}
        & \textbf{99.6}
        & \textbf{100.0}
        & \textbf{99.8}
        & 97.4
        & \textbf{99.2}
        & \textbf{83.9}
        & 85.6
        & 79.6
        & 95.2
        & 91.0
        & 91.9
        & 84.1
        & \textbf{86.86} \\

        \bottomrule
    \end{tabular*}\vspace{-5pt}
    \endgroup
\end{table*}
\section{Experiments}
\label{sec:exp}

We evaluate WAIM in simulation and on real robots, focusing on benchmark
performance, cross-embodiment data scaling, held-out task transfer, and the
effect of action representation. We evaluate on LIBERO, LIBERO-Plus, RoboTwin
2.0, and RoboColiseum~\citep{huang2026frontierllmsenterworld}, and conduct
real-robot experiments on Franka and AgiBot G2 embodiments. We select these
platforms for their substantial structural differences, which provide a
sufficiently heterogeneous setting to evaluate
whether a single jointly trained model can support manipulation across embodiments.
Detailed evaluation protocols are provided in the supplementary material.

We jointly train WAIM on around 7,000 hours of simulation and real-robot
demonstrations. The data sources include AgiBot World~\citep{agibotworldbeta},
RoboCasa~\citep{robocasa}, RoboCasa365~\citep{robocasa365},
RoboTwin 2.0~\citep{pmlr-v306-chen26j}, Genie Sim 3.0~\citep{geniesim3},
and LIBERO~\citep{libero}, as summarized in Figure~\ref{fig:training_data}.
The mixture combines demonstrations across robot embodiments and manipulation
environments to supervise a shared visual motion prediction objective. 

\label{sec:exp:sim}

We compare WAIM with representative VLAs and WAMs. Tables~\ref{tab:libero}, \ref{tab:robotwin}, and
\ref{tab:robocoliseum} report results on the simulation benchmarks. LIBERO
evaluates multi-task and long-horizon manipulation, LIBERO-Plus evaluates
robustness to distribution shifts, and RoboColiseum evaluates multiple
dimensions of manipulation capability.
Baseline results in these tables are reported from their respective published papers and official leaderboards.

Leveraging our shared visual action plan, WAIM consistently outperforms all VLA and WAM baselines across every benchmark (Tables~\ref{tab:libero}, \ref{tab:robotwin}, and~\ref{tab:robocoliseum}), exhibiting superior cross-embodiment generalization and resilience to distribution shifts.

\noindent\textbf{Single-model evaluation.}
All WAIM results across the four benchmarks use the same jointly trained
parameters, with no benchmark-specific fine-tuning or checkpoint selection.
The embodiment identity selects the corresponding action decoder within this
model. This protocol tests whether the shared planner serves different task
suites while retaining the execution interface of each represented robot.


\subsection{Cross-Embodiment Data Scaling}
\label{sec:exp:scaling}

\begin{figure}[!ht]
    \centering
    \includegraphics[width=\columnwidth]{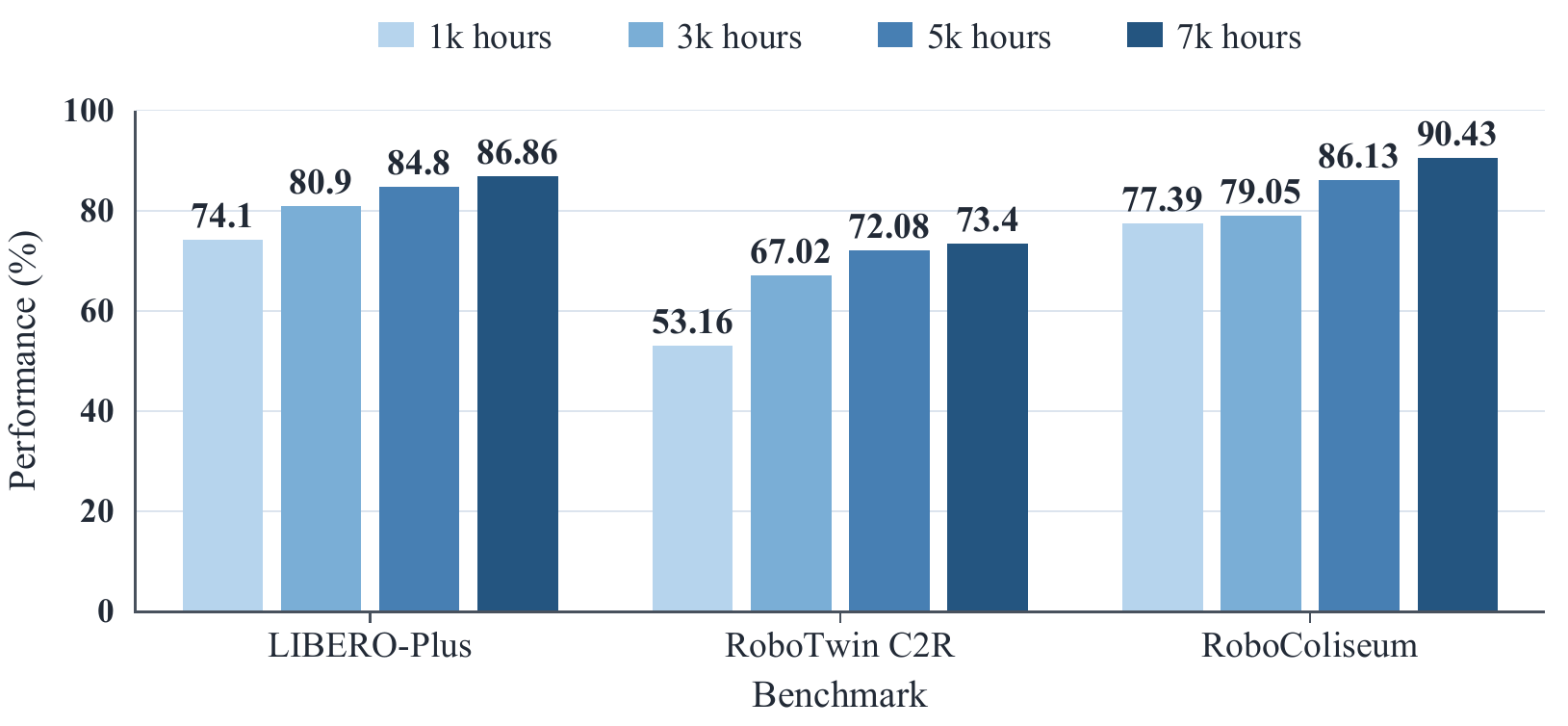}
    \caption{Performance with increasing cross-embodiment training data.
    Training on 1k, 3k, 5k, and 7k hours of demonstrations yields consistent
    improvements on LIBERO-Plus, RoboTwin 2.0 Clean2Random (C2R), and
    RoboColiseum. Colors indicate training data scale; scores are percentages.}\vspace{-8pt}
    \label{fig:scaling}
\end{figure}

We evaluate how WAIM performance changes as the amount of cross-embodiment
training data increases from 1,000 to 3,000, 5,000, and 7,000 hours. The
benchmark evaluation protocols and target-embodiment action-labeled data are
held fixed, while additional demonstrations from other embodiments supervise
the shared visual planner. Figure~\ref{fig:scaling} shows consistent performance
improvements on LIBERO-Plus, RoboTwin 2.0 Clean2Random (C2R), and RoboColiseum.
From 1,000 to 7,000 hours, the reported scores increase from 74.10\% to
86.86\% on LIBERO-Plus, from 53.16\% to 73.4\% on RoboTwin C2R, and from
77.39\% to 90.43\% on RoboColiseum. These trends support the benefit of
scaling cross-embodiment training data across the three benchmarks.

\subsection{Cross-Embodiment Task Transfer}
\label{sec:exp:generalization}

We evaluate cross-embodiment transfer on five held-out RoboTwin tasks. For each
task, demonstrations from the target robot are excluded from training, while
same-task demonstrations from other robot arms are available to both jointly
trained models. We compare a baseline trained without action images with WAIM,
which uses action images as the shared visual motion plan. In both conditions,
the target-arm action decoder is trained on the target robot's demonstrations
of the remaining RoboTwin tasks and receives no action supervision from the
held-out tasks. For WAIM, demonstrations of the held-out tasks from source
robots supervise the shared video branch and the corresponding source-robot
action decoders, without providing numerical-action supervision to the target
decoder. Both models are evaluated on the same five tasks using the
RoboTwin target robot and the same protocol, with 100 rollouts per task.
Table~\ref{tab:generalization} reports per-task success rates and their mean.
This comparison tests whether the action-image representation improves the use
of same-task demonstrations from other embodiments when transferring to a
target robot with no demonstrations of those tasks.

\begin{figure*}[!ht]
    \centering
    \includegraphics[width=\textwidth]{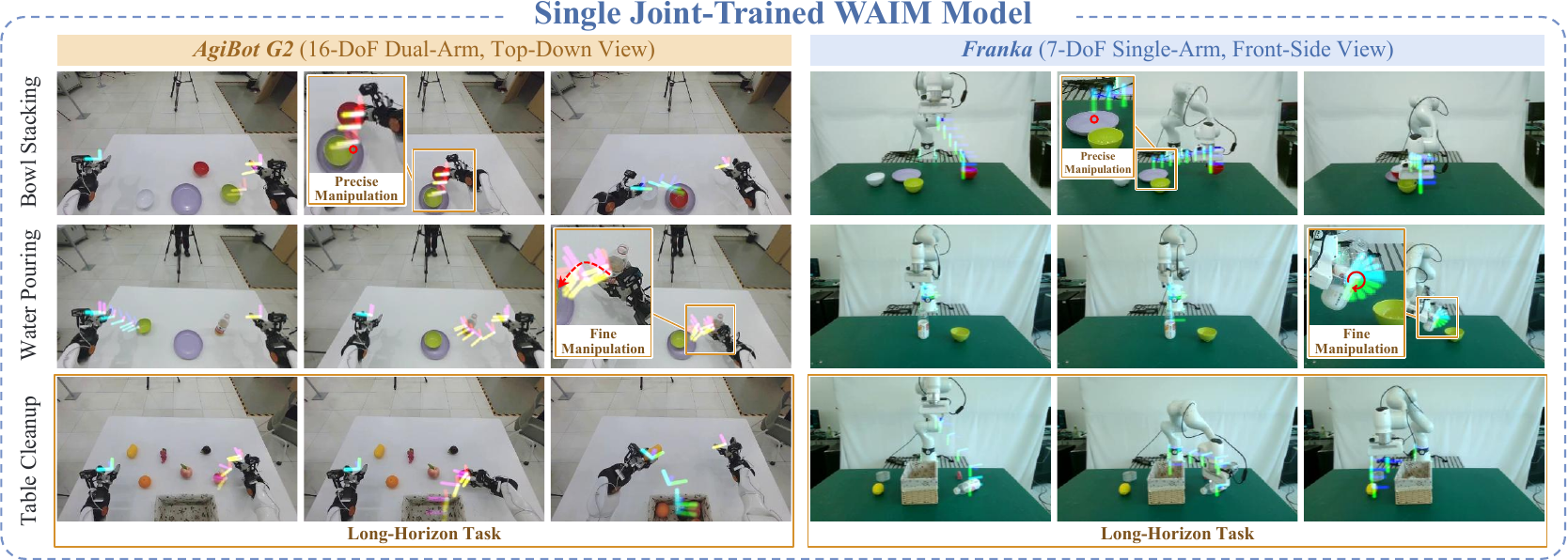}
    \caption{Real-robot execution and predicted action images for Franka and
    AgiBot G2 across three tasks.}\vspace{-5pt}
    \label{fig:real_world_results}
\end{figure*}
\begin{table}[t]
    \centering
    \caption{RoboTwin 2.0 Clean2Random evaluation~\citep{pmlr-v306-chen26j}.
    Success rates (\%) under clean-only training.}
    \label{tab:robotwin}
    \small
    \setlength{\tabcolsep}{1pt}
    \begin{tabular*}{\linewidth}{@{\extracolsep{\fill}}p{0.40\linewidth}*{3}{>{\centering\arraybackslash}p{0.13\linewidth}}@{}}
        \toprule
        \parbox[c][4ex][c]{0.95\linewidth}{\centering\textbf{Method}} & \parbox[c][4ex][c]{\linewidth}{\centering\textbf{Clean2}\\[-1pt]\textbf{Clean}} & \parbox[c][4ex][c]{\linewidth}{\centering\textbf{Clean2}\\[-1pt]{\scriptsize\textbf{Random}}} & \parbox[c][4ex][c]{\linewidth}{\centering\textbf{Overall}} \\
        \midrule
        \rowcolor{tablegroupgray}
        \multicolumn{4}{l}{\textit{Vision-Language-Action Models (VLA)}} \\
        GR00T-N1.7~\citep{grootn1} & 43.6 & 20.7 & 32.1 \\
        StarVLA~\citep{starvla} & 58.1 & 10.6 & 34.4 \\
        X-VLA~\citep{xvla} & 68.0 & 20.9 & 44.5 \\
        Spatial Forcing~\citep{spatialforcing} & 77.2 & 26.7 & 52.0 \\
        ABot-M0~\citep{abotm0} & 70.7 & 36.0 & 55.4 \\
        $\pi_{0.5}$~\citep{pi05} & 73.1 & 47.9 & 60.5 \\
        GigaBrain-0.7~\citep{gigabrain} & 66.8 & 67.9 & 67.4 \\
        Qwen-RobotManip-Context~\citep{qwenrobotmanip} & 84.7 & 69.4 & 77.1 \\
        \midrule
        \rowcolor{tablegroupgray}
        \multicolumn{4}{l}{\textit{World Action Models (WAM)}} \\
        AHA-WAM~\citep{ahawam} & 64.3 & 3.2 & 33.8 \\
        Fast-WAM~\citep{fastwam} & 77.8 & 1.9 & 39.9 \\
        X-WAM~\citep{xwam} & 70.0 & 25.8 & 47.9 \\
        4D-WAM~\citep{4dwam} & 81.5 & 41.8 & 61.7 \\
        OpenWAM-$\alpha$~\citep{openwam} & 89.4 & 48.7 & 69.0 \\
        InternW0-$\Delta$~\citep{internw0} & \textbf{90.0} & 71.9 & 81.0 \\
        \midrule
        \textbf{WAIM (ours)} & 89.6 & \textbf{73.4} & \textbf{81.5} \\
        \bottomrule
    \end{tabular*}
\end{table}

\begin{table}[t]
    \centering
    \caption{RoboColiseum performance on the Instruction Following and
    Robustness tracks. Reported scores are percentages.}
    \label{tab:robocoliseum}
    \small
    \setlength{\tabcolsep}{3pt}
    \begin{tabularx}{\linewidth}{@{}>{\raggedright\arraybackslash}X*{2}{>{\centering\arraybackslash}p{0.27\linewidth}}@{}}
        \toprule
        \parbox[c][4ex][c]{\linewidth}{\raggedright\textbf{Method}} & \parbox[c][4ex][c]{\linewidth}{\centering\textbf{Instruction}\\\textbf{Following}} & \parbox[c][4ex][c]{\linewidth}{\centering\textbf{Robustness}} \\
        \midrule
        \rowcolor{tablegroupgray}
        \multicolumn{3}{l}{\textit{Vision-Language-Action Models (VLA)}} \\
        GR00T N1.7~\citep{grootn1} & 64.6 & 53.8 \\
        InternVLA-A1.5~\citep{internvla} & 65.0 & 57.5 \\
        $\pi_{0.5}$~\citep{pi05} & 74.6 & 61.3 \\
        ACoT-VLA~\citep{acotvla} & 75.7 & 62.2 \\
        Xiaomi-Robotics-1~\citep{xiaomirobotics1} & 76.97 & 65.82 \\
        DM0.5~\citep{dm05} & 84.44 & 73.44 \\
        \midrule
        \rowcolor{tablegroupgray}
        \multicolumn{3}{l}{\textit{World Action Models (WAM)}} \\
        OpenWAM-$\alpha$~\citep{openwam} & 68.42 & 58.78 \\
        GigaBrain-0.7~\citep{gigabrain} & 81.66 & 68.0 \\
        GO-3 Nano Preview~\citep{geact20} & 89.1 & 82.78 \\
        \midrule
        \textbf{WAIM (ours)} & \textbf{90.43} & \textbf{88.09} \\
        \bottomrule
    \end{tabularx}
\end{table}



\subsection{Real-World Performance}
\label{sec:exp:real}

We evaluate WAIM on three manipulation tasks---\emph{bowl stacking},
\emph{water pouring}, and \emph{table cleanup}---using two highly heterogeneous real-robot
embodiments: Franka and AgiBot G2, with 20 trials per task on each platform.
Table~\ref{tab:real} reports success rates for the six task--embodiment pairs
and their overall average. WAIM uses one jointly trained model across both
embodiments, whereas each baseline is trained separately for each embodiment.
Figure~\ref{fig:real_world_results} shows representative executions and
predicted action images. Additional visualizations and demonstration videos
are provided in the supplementary material.

WAIM outperforms $\pi_{0.5}$ in four of the six task--embodiment pairs and
FastWAM in all six. The largest improvements over $\pi_{0.5}$ occur in Franka tasks:
success increases from 30\% to 60\% in water pouring and from 70\% to 90\% in table cleanup, gains of 30 and 20 percentage points, respectively. For bowl stacking, success improves from 85\% to 90\% on Franka and from 60\% to 75\%
on AgiBot G2. These results demonstrate that a single WAIM model can support both
embodiments while outperforming separately trained baselines in most of the
evaluated task--embodiment combinations.


\subsection{Ablation Studies}
\label{sec:exp:ablation}

All ablations use the same 1,000-hour training-data configuration. We report
the average LIBERO-Plus performance, expressed as a success rate (\%).
Table~\ref{tab:ablation} compares action representations and action-image
generation methods. The representation comparisons hold training data,
model capacity, and training budgets fixed. The rendering ablations preserve
the remaining training and execution pipeline.

\noindent\textbf{Action representation.}
Action images achieve 74.10\% success, exceeding direct end-effector pose
prediction (60.10\%) and optical flow (63.40\%) by 14.00 and 10.70 percentage
points, respectively. The comparison with numerical end-effector targets
indicates that visual encoding improves manipulation beyond using common
end-effector motion semantics alone. Optical flow captures image motion and may include changes unrelated to robot control. In contrast, action images explicitly encode end-effector poses and gripper states, providing a more compact, action-focused prediction target. Together, these comparisons support the value of combining shared motion semantics with a visual prediction target.

\begin{table}[!ht]
    \centering
    \caption{Cross-embodiment zero-shot task transfer on RoboTwin. Success rates (\%) over 100 rollouts per held-out task. Both models are co-trained across embodiments, comparing the baseline without action images against our approach.}
    \label{tab:generalization}
    \small
    \setlength{\tabcolsep}{3pt}
    \begin{tabularx}{\linewidth}{@{}>{\raggedright\arraybackslash}X*{2}{>{\centering\arraybackslash}p{0.27\linewidth}}@{}}
        \toprule
        \textbf{Held-out Task} & \textbf{Baseline} & \textbf{Ours} \\
        \midrule
        Grab roller & 22 & \textbf{64} \\
        Open laptop & 13 & \textbf{38} \\
        Pick dual bottles & 24 & \textbf{78} \\
        Place burger fries & 37 & \textbf{55} \\
        Shake bottle & 35 & \textbf{69} \\
        \midrule
        \textbf{Avg.} & 26.2 & \textbf{60.8} \\
        \bottomrule
    \end{tabularx}
\end{table}
\begin{table}[!ht]
    \centering
    \scriptsize
    \setlength{\tabcolsep}{2pt}
    \caption{Real-world success rates (\%) over 20 trials per task for three
tasks across Franka and AgiBot G2. WAIM uses one model across embodiments while
baselines are trained separately per embodiment.}
    \label{tab:real}
    \setlength{\tabcolsep}{0pt}
    \begin{tabular}{@{}>{\raggedright\arraybackslash}p{0.18\linewidth}*{6}{>{\centering\arraybackslash}p{0.105\linewidth}}>{\centering\arraybackslash}p{0.18\linewidth}@{}}
        \toprule
        \multirow{2}{*}{\textbf{Method}} & \multicolumn{2}{c}{\shortstack{\textbf{Bowl}\\\textbf{stacking}}} & \multicolumn{2}{c}{\shortstack{\textbf{Water}\\\textbf{pouring}}} & \multicolumn{2}{c}{\shortstack{\textbf{Table}\\\textbf{cleanup}}} & \multirow{2}{*}{\textbf{Avg.}} \\
        \cmidrule(lr){2-3}\cmidrule(lr){4-5}\cmidrule(lr){6-7}
        & \parbox[c][2.4ex][c]{\linewidth}{\centering\textbf{Franka}} & \shortstack{\textbf{AgiBot}\\\textbf{G2}} & \parbox[c][2.4ex][c]{\linewidth}{\centering\textbf{Franka}} & \shortstack{\textbf{AgiBot}\\\textbf{G2}} & \parbox[c][2.4ex][c]{\linewidth}{\centering\textbf{Franka}} & \shortstack{\textbf{AgiBot}\\\textbf{G2}} & \\
        \midrule
        $\pi_{0.5}$~\citep{pi05} & 85 & 60 & 30 & \textbf{40} & 70 & \textbf{80} & 60.83 \\
        FastWAM~\citep{fastwam} & 45 & 45 & 20 & 30 & 50 & 70 & 43.33 \\
        \textbf{WAIM (ours)} & \textbf{90} & \textbf{75} & \textbf{60} & \textbf{40} & \textbf{90} & 75 & \textbf{71.67} \\
        \bottomrule
    \end{tabular}
\end{table}

\begin{table}[!ht]
    \centering
    \small
    \caption{Ablations on action representations and action-image generation methods using 1,000 hours of training data. Entries are average LIBERO-Plus success rates (\%).}
    \label{tab:ablation}
    \setlength{\tabcolsep}{3pt}
    \begin{tabularx}{\linewidth}{@{}>{\raggedright\arraybackslash}Xr@{}}
        \toprule
        \textbf{Variant} & \textbf{LIBERO-Plus avg. (\%)} \\
        \midrule
        \rowcolor{tablegroupgray}
        \multicolumn{2}{l}{\textit{Action representation}} \\
        End-effector pose & 60.10 \\
        Optical flow & 63.40 \\
        Action images (ours) & 74.10 \\
        \midrule
        \rowcolor{tablegroupgray}
        \multicolumn{2}{l}{\textit{Action-image generation method}} \\
        w/o Gaussian smoothing & 68.34 \\
        w/o gripper tint & 71.06 \\
        w/o depth-dependent scaling & 72.27 \\
        \midrule
        \textbf{WAIM (full, action images)} & \textbf{74.10} \\
        \bottomrule
    \end{tabularx}\vspace{-8pt}
\end{table}

\noindent\textbf{Action-image generation.}
We ablate three rendering components described in
Sec.~\ref{sec:method:actimg}: Gaussian smoothing of the rendered axis lines,
gripper tint for encoding closedness, and depth-dependent scaling of the
orientation axes. Removing Gaussian smoothing reduces success from 74.10\%
to 68.34\%, the largest drop among these ablations (5.76 percentage points).
Removing gripper tint lowers success to 71.06\%, a decrease of 3.04 points;
removing depth-dependent scaling lowers it to 72.27\%, a decrease of 1.83
points. Each tested component contributes to the full configuration under
this evaluation. The larger drop without Gaussian smoothing suggests that
smooth visual targets are useful for learning action-image predictions,
while the other ablations support retaining explicit gripper-state encoding
and scale-based depth cues.

\subsection{Attention Visualization}
\label{sec:exp:attention}

\begin{figure}[t]
    \centering
    \includegraphics[width=\columnwidth]{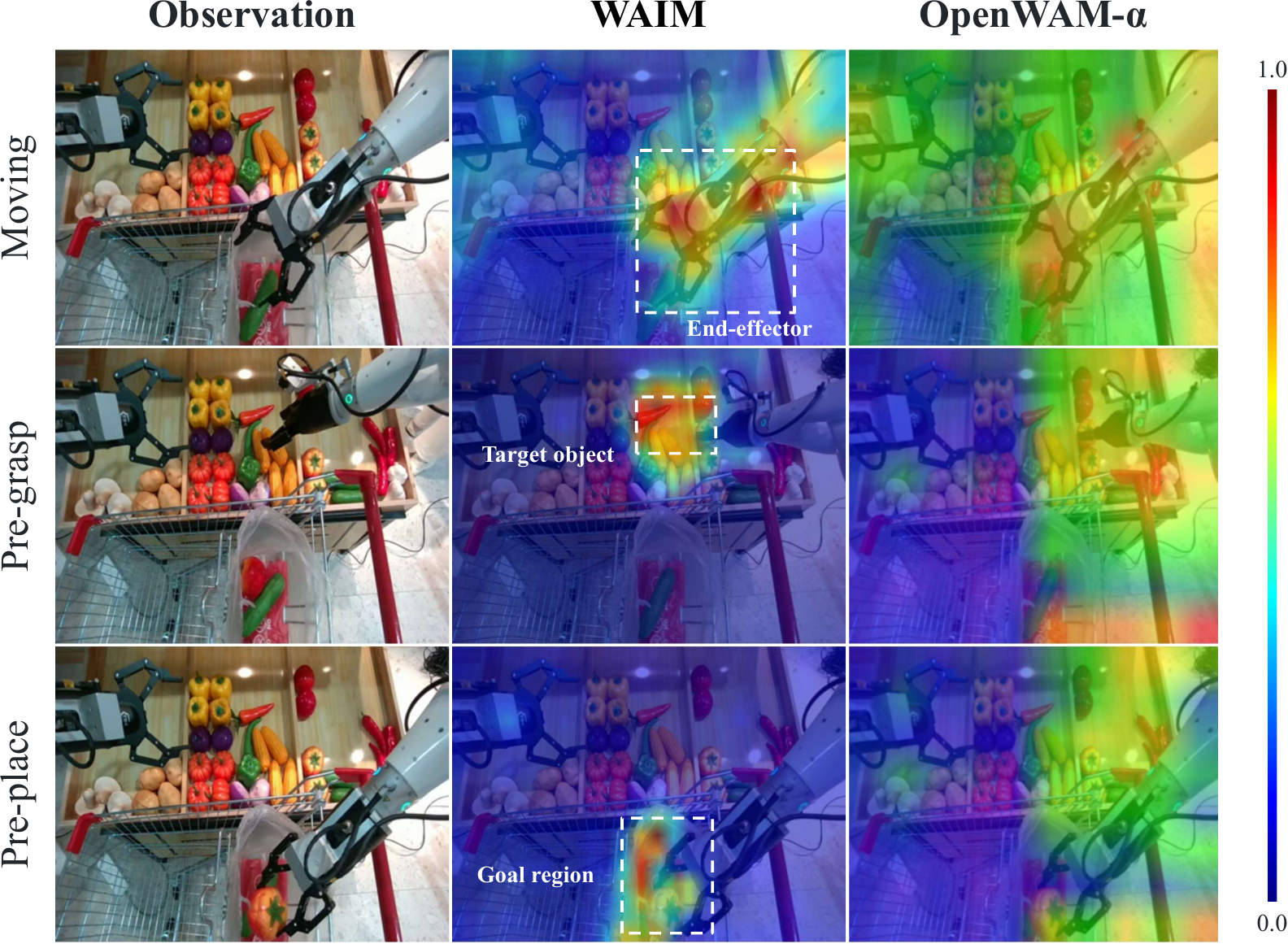}
    \caption{Attention to the current observation during task execution.
    Columns show the observation, attention from WAIM's action-image tokens,
    and attention from OpenWAM-$\alpha$'s action tokens. Rows show moving,
    pre-grasp, and pre-place stages.}\vspace{-8pt}
    \label{fig:attention}
\end{figure}

Figure~\ref{fig:attention} compares attention from WAIM's action-image tokens
and OpenWAM-$\alpha$'s action tokens~\citep{openwam} to the current observation
at three stages of task execution. In the examples shown, WAIM concentrates
attention on the end-effector during motion, the target object before grasping,
and the goal region before placement. OpenWAM-$\alpha$ exhibits more diffuse
attention, with substantial responses outside these interaction regions.
The changing focus of WAIM's attention follows the regions relevant to the
current manipulation stage. This qualitative comparison is consistent with
action-image prediction attending to the robot and scene regions involved in
the intended motion.

\section{Conclusion}
\label{sec:conclusion}

We present World Action Image Models (WAIMs), which use action images as
common motion representations across embodiments and visual prediction targets
compatible with pretrained video models. Experiments show that WAIM transfers skills to target-robot
tasks demonstrated only by other robots and benefits
from large cross-embodiment data, supporting manipulation across
simulation benchmarks and real platforms within a jointly trained model.

The current formulation relies on end-effector and gripper-state supervision
and camera geometry for action-image construction, and maintains a separate
action decoder for each embodiment. Future work will investigate learning
shared motion representations from less structured demonstrations, adapting
the execution interface to previously unseen robots, and reducing the
inference cost of joint visual and action prediction.

\section{LLM Statement}
\label{sec:llm_statement}

We used the large language model GPT-6-Astra to assist with polishing the
manuscript's language and writing, preparing its \LaTeX{} formatting and
layout, and organizing and analyzing experimental results. The authors are
responsible for verifying the model-assisted text, analyses, and references,
and for the accuracy and integrity of the final manuscript.

{
    \small
    \bibliographystyle{ieeenat_fullname}
    \bibliography{main}
}

\clearpage
\appendix
\maketitlesupplementary

\setcounter{figure}{0}
\setcounter{table}{0}
\renewcommand{\thefigure}{S\arabic{figure}}
\renewcommand{\thetable}{S\arabic{table}}
\renewcommand{\theHfigure}{S.\arabic{figure}}
\renewcommand{\theHtable}{S.\arabic{table}}
\section{Data and Training}
\label{sec:supp:data_training}

\subsection{Training Details}
\label{sec:supp:setup}

\noindent\textbf{Model initialization.}
We initialize WAIM's shared video branch from the pretrained PAIWorld
backbone~\citep{paiworld}. The branch jointly predicts future RGB and
action-image sequences across embodiments. Each embodiment-specific decoder
learns to generate numerical action chunks from demonstrations for its robot.

We train WAIM in a single run using the configuration listed in
Table~\ref{tab:supp:training}.

\begin{table}[!ht]
    \centering
    \caption{\textbf{Training hyperparameters and compute.}}
    \label{tab:supp:training}
    \small
    \begin{tabularx}{\linewidth}{@{}lX@{}}
        \toprule
        Parameter                           & Value                                       \\
        \midrule
        Optimizer                           & AdamW                                       \\
        Learning rate                       & $10^{-4}$ to $6\times10^{-6}$, linear decay \\
        Global batch size                   & $768$                                       \\
        Training iterations                 & $100{,}000$                                 \\
        Initial video-branch warm-up        & $30{,}000$ iterations                       \\
        RGB loss weight                     & $1$                                         \\
        Action-image loss weight            & $1$                                         \\
        Action decoder loss weight          & $10$                                        \\
        Proprioceptive conditioning dropout & $25\%$                                      \\
        VLM feature dropout                 & $50\%$                                      \\
        Static steps per window boundary    & At least $9$ at each end                    \\
        Training compute                    & Approx.\ $20{,}000$ NVIDIA H200 GPU-hours   \\
        \bottomrule
    \end{tabularx}
\end{table}

\noindent\textbf{Decoder conditioning.}
During training, the action decoder receives concatenated VLM language features and proprioceptive features, which are randomly dropped with probabilities of 50\% and 25\%, respectively. This dropout encourages the decoder to use motion cues from the action images.

\noindent\textbf{Training on heterogeneous demonstrations.}
We use the same three-view layout for current observations, future RGB
frames, and action images. The first two views are an external camera and
a wrist camera. The third is a second external camera for RoboCasa and a
second wrist camera for bimanual robots such as those in RoboTwin. For
two-camera datasets such as LIBERO, we fill the third view with zeros. A
per-example mask gives the missing view zero weight in the video loss and
excludes its tokens from the visual features provided to the action decoder.

Action-chunk lengths vary across datasets, while the shared video branch
predicts $32$ consecutive future action-image frames for each available view.
For each example, we restrict the action decoder's cross-attention to the
frames aligned with its labeled action chunk. For example, for a $16$-step
chunk, the decoder attends to frames $1$--$16$ for each available view; frames
$17$--$32$ are masked from this cross-attention layer.

\noindent\textbf{Static-window filtering.}
Before sampling training windows, we measure changes in end-effector pose
and gripper state between consecutive steps. We normalize each absolute
change by half the range of the corresponding action dimension in the
dataset statistics. We classify a step as static if the maximum normalized
pose and gripper changes across arms each fall below their respective
thresholds. We discard a window when both
its start and its end contain at least $9$ consecutive static steps.

\subsection{Flow-Matching Objectives}
\label{sec:supp:flow_matching}

Let $\mathbf{x}$ denote a clean training target and $\boldsymbol{\epsilon}$
a sample from the noise distribution. An interpolation path
$\mathbf{x}_{\tau}=I_{\tau}(\boldsymbol{\epsilon},\mathbf{x})$ connects noise
at $\tau=0$ to data at $\tau=1$. Here, $\tau$ is the flow time, distinct from
the timestamps of robot observations and actions. Flow matching trains a
conditional velocity predictor by minimizing
\begin{equation}
    \mathcal{L}_{\mathrm{FM}}
    = \mathbb{E}\!\left[
        \left\|v_{\theta}(\mathbf{x}_{\tau},\tau;\mathbf{c})
        - \partial_{\tau}\mathbf{x}_{\tau}\right\|_2^2
        \right],
    \label{eq:supp:flow_matching}
\end{equation}
where $\mathbf{c}$ denotes the conditioning inputs and the expectation is over
training examples, noise samples, and flow times. In the standard straight-line
parameterization of rectified flow, the path and its target velocity are
\begin{equation}
    \begin{aligned}
        \mathbf{x}_{\tau}                & = (1-\tau)\boldsymbol{\epsilon}+\tau\mathbf{x}, \\
        \partial_{\tau}\mathbf{x}_{\tau} & = \mathbf{x}-\boldsymbol{\epsilon}.
    \end{aligned}
    \label{eq:supp:rectified_flow}
\end{equation}

The video branch uses the VAE latents of future RGB observations and
action-image sequences as clean targets. It jointly processes both noised
latent sequences conditioned on the current observations and instruction.
The rectified-flow losses $\mathcal{L}_{\text{rgb}}$ and
$\mathcal{L}_{\text{plan}}$ supervise the corresponding velocity predictions.
For embodiment $b$, the clean action target is a chunk of $K$ consecutive
numerical actions. The decoder predicts the flow velocity for the noised
chunk conditioned on shared visual features, language, and proprioception.
This prediction is supervised by $\mathcal{L}_{\text{action}}^{(b)}$.
The weights of the three losses are listed in Table~\ref{tab:supp:training}.

\subsection{Data Curation}
\label{sec:supp:data}

\noindent\textbf{Calibration quality control.}
We expect the origin of the rendered pose axes to align with the fingertips in the corresponding RGB frames. However, we observed calibration offsets in most DROID episodes and a small subset of AgiBot World episodes. Because such offsets misalign motion supervision with the visual scene, we exclude DROID from the final training mixture and filter out the misaligned AgiBot World episodes.


\noindent\textbf{Action-image rendering.}
At each timestamp, we initialize a black $384\times288$ RGB image
(width by height) for each camera. For external views, we transform the
fingertip reference point into camera coordinates and project it using intrinsics
scaled to the output resolution. When the recorded pose refers to the
flange, we first apply the robot-specific offset along the gripper's
approach axis. Let $z$ denote the fingertip depth in meters and $f$ the
camera focal length in pixels used to scale the axes. For a valid projected
center, we use the same depth-dependent scale $s=fL/\max(z,0.10)$ for
all three axes, with $L=0.08$ meters. We rotate each unit axis into camera
coordinates and multiply its two image-plane components by $s$ to obtain
the endpoint offset from the projected center.

We apply Gaussian smoothing to each axis segment based on the pixel's
distance to the segment, with a nominal standard deviation of $s/8$ pixels.
We assign colors by axis and arm and combine overlapping strokes by taking
the maximum in each RGB channel. Each wrist view encodes the corresponding
gripper state through gripper tint. For normalized closedness $g\in[0,1]$,
the background channel intensity is $0.25g$ on a $[0,1]$ scale. We use blue
for a single-arm wrist, and blue for the left wrist and red for the right
wrist on bimanual robots. In this configuration, external views show the
pose axes on a black background.

\noindent\textbf{Dataset-level rebalancing.}
We balance training data across sources and apply task-level quotas within
AgiBot World. Table~\ref{tab:supp:mixture} reports the original and balanced
shares for the six sources shown in the main paper's training data figure.
We initialize each source's sampling weight in proportion to the square
root of its eligible window count, then apply source-specific bounds.
The sampler keeps each source's share close to its target over intervals
of $1{,}000$ training iterations. The RoboTwin embodiments share a source
weight and retain separate decoders. AgiBot World accounts for $62.55\%$
of indexed windows and receives $31.85\%$ of the sampling allocation.

\begin{table}[!ht]
    \centering
    \caption{\textbf{Cross-embodiment training data mixture.}
        The original share measures the relative number of indexed training
        windows. The sampling share measures the fraction allocated to each
        source after balancing. Each column is normalized over the six sources
        shown. Values are rounded to two decimal places.}
    \label{tab:supp:mixture}
    \small
    \begin{tabular*}{\linewidth}{@{\extracolsep{\fill}}lrr@{}}
        \toprule
        Source & Original (\%) & Sampling (\%) \\
        \midrule
        AgiBot World     & $62.55$ & $31.85$ \\
        RoboCasa         & $12.60$ & $18.22$ \\
        RoboTwin $2.0$   & $11.95$ & $17.77$ \\
        RoboCasa365      & $10.00$ & $16.35$ \\
        Genie Sim $3.0$  &  $2.72$ & $13.28$ \\
        LIBERO           &  $0.17$ &  $2.54$ \\
        \bottomrule
    \end{tabular*}
\end{table}

\begin{figure*}[!t]
    \centering
    \includegraphics[width=0.96\textwidth]{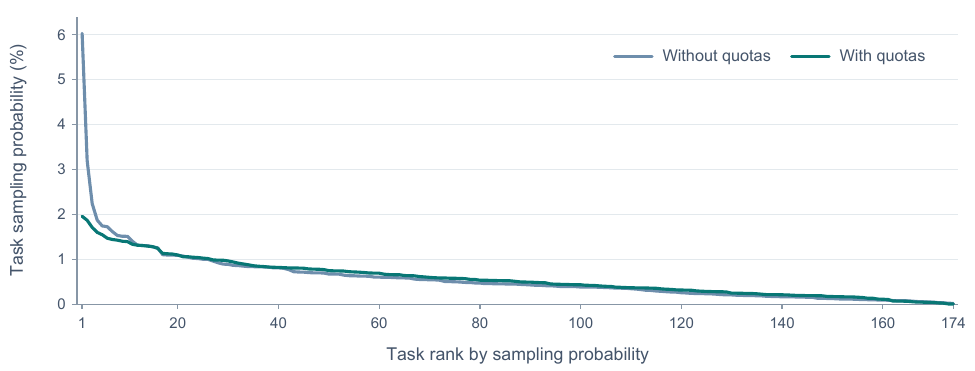}
    \caption{\textbf{Task sampling probabilities with and without per-task quotas.}
        We rank the $174$ AgiBot World tasks by decreasing sampling probability
        separately for the two settings. Under uniform episode sampling, the
        probability of drawing a task equals its episode count divided by the
        pool size. The manifest contains $136{,}598$ episodes after calibration
        screening. Applying per-task quotas gives an estimated pool of
        $61{,}338$ episodes before training-window indexing.}
    \label{fig:supp:sampling}
\end{figure*}

\noindent\textbf{Per-task quotas for AgiBot World tasks.}
The number of demonstrations varies widely across AgiBot World tasks. After checking calibration, we limit the number of episodes retained for each task using per-task quotas. If a task has more candidate episodes than its quota allows, we select episodes at evenly spaced intervals from the list sorted by episode ID; otherwise, we keep all candidates. We then construct training windows from the retained episodes. With uniform sampling over episodes, the 20 tasks with the highest sampling probabilities account for 35.2\% of the total probability without quotas, compared with 28.0\% with quotas.
(Figure~\ref{fig:supp:sampling}).

\section{Evaluation Protocol}
\label{sec:supp:evaluation}

\subsection{Simulation Benchmarks}

We use the same jointly trained parameters for the four simulation
benchmarks. The robot identity selects its action decoder. We use no
benchmark-specific fine-tuning or checkpoint selection. For benchmarks
with binary outcomes, a task's success rate is the fraction of trials
in which the environment registers task completion.

\noindent\textbf{LIBERO.}
We evaluate the Spatial, Object, Goal, and Long suites of
LIBERO~\citep{libero}. Each suite contains $10$ tasks. For each task, we
reset the simulator to each of $50$ saved initial states, giving $2{,}000$
trials across the four suites. We allow $10$ settling steps before the
first policy query. The policy has up to $220$, $280$, $300$, and $520$
steps in Spatial, Object, Goal, and Long, respectively. An episode ends
when the environment signals success or the step budget expires. Each
suite score averages its ten task success rates, and the overall score
averages the four suites.

\noindent\textbf{LIBERO-Plus.}
LIBERO-Plus~\citep{liberoplus} applies controlled perturbations to the same
$40$ tasks. The policy receives the benchmark's rewritten instruction for
language perturbations and the original instruction for the other six
categories. We report success rates by category. The overall rate is the
fraction of successful trials across all $10{,}030$ cases
(Table~\ref{tab:supp:plus}).

\begin{table}[!ht]
    \centering
    \caption{\textbf{LIBERO-Plus evaluation cases.} Case counts from
        the published benchmark~\citep{liberoplus} give the denominators
        for the seven perturbation categories.}
    \label{tab:supp:plus}
    \small
    \begin{tabular*}{\linewidth}{@{\extracolsep{\fill}}lr@{}}
        \toprule
        Perturbation & Evaluation cases \\
        \midrule
        Camera viewpoint     & $1{,}599$ \\
        Robot initial state  & $1{,}550$ \\
        Language instruction & $1{,}537$ \\
        Lighting             & $1{,}142$ \\
        Background texture   & $1{,}076$ \\
        Sensor noise         & $1{,}601$ \\
        Object layout        & $1{,}525$ \\
        \midrule
        Total                & $10{,}030$ \\
        \bottomrule
    \end{tabular*}
\end{table}

\noindent\textbf{RoboTwin.}
We evaluate RoboTwin~$2.0$~\citep{pmlr-v306-chen26j} under clean-only
training for the target benchmark. Clean2Clean uses clean test scenes.
Clean2Random introduces changes such as background textures, lighting,
and tabletop clutter. In each condition, the evaluator first checks
that an expert can solve the sampled scene. The policy then attempts
the task from that initialization, and the task's success predicate
determines the outcome. We use $100$ policy rollouts per task in each
condition and average the two condition scores for the overall result.

For the separate transfer evaluation, we withhold the target robot's
demonstrations of five tasks while retaining source-robot demonstrations
of those tasks. The target decoder receives action supervision from the
remaining tasks. We evaluate both WAIM and the baseline without action
images on $100$ target-robot rollouts per held-out task and report the
mean across the five tasks.

\noindent\textbf{RoboColiseum.}
We report the Instruction Following and Robustness tracks separately.
The first tests whether the robot satisfies constraints in the instruction,
such as selecting an object by color or quantity. The second varies
conditions such as camera position, lighting, and instruction wording.
The benchmark protocol described by
\citet{huang2026frontierllmsenterworld} assigns credit for completed
substeps. It first averages substep scores within each task and then
averages the task scores within each track. We report the native track
scores on a percentage scale.


\begin{figure*}[!t]
    \centering
    \includegraphics[width=\textwidth,height=0.95\textheight,keepaspectratio]{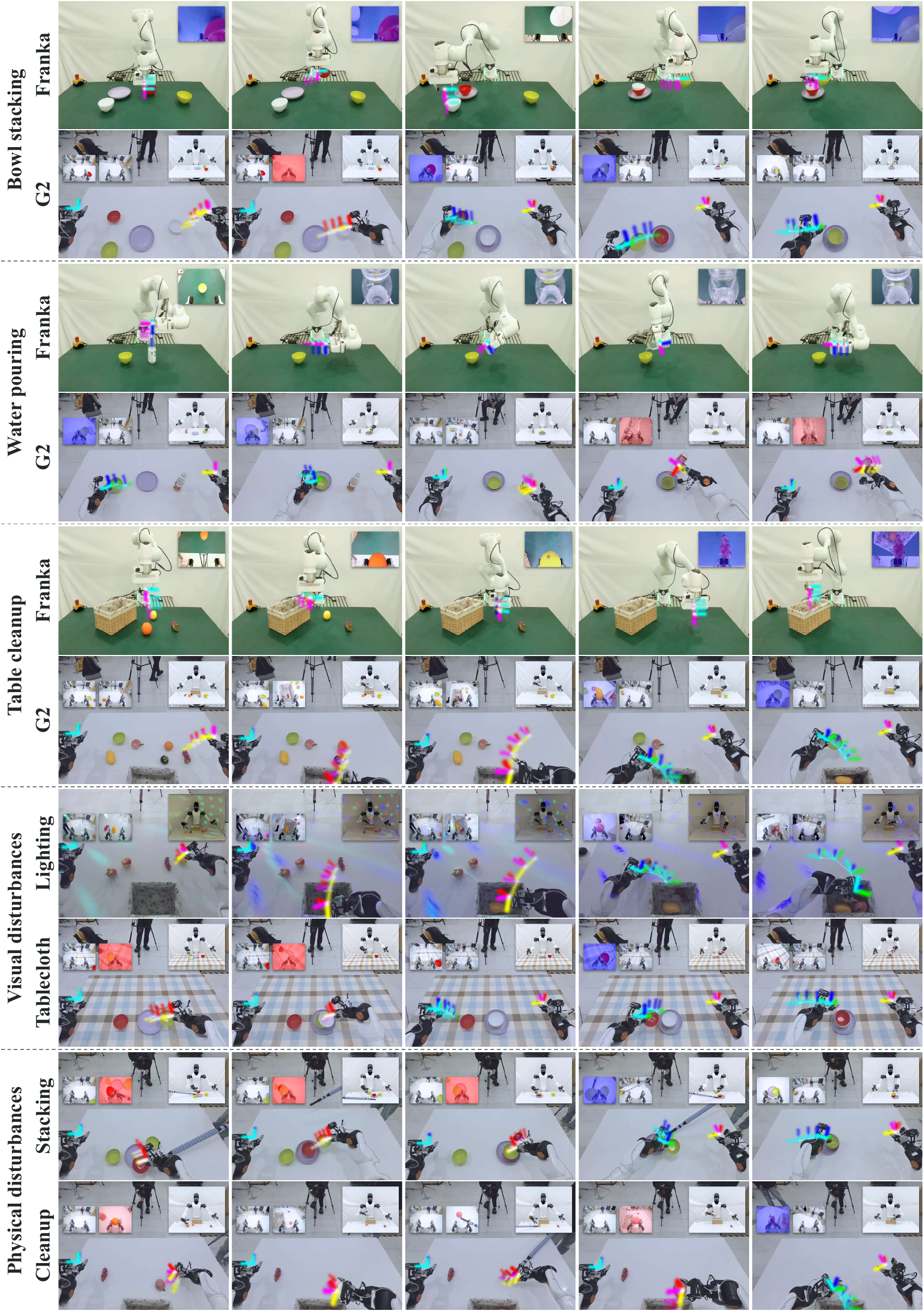}
    \caption{\textbf{Real-robot executions and predicted action images.}
        The first three groups show bowl stacking, water pouring, and table
        cleanup on Franka and AgiBot G2. The last two show G2 under visual
        and physical disturbances.}
    \label{fig:supp-real-world-results}
\end{figure*}

\subsection{Inference and Action Execution}
\label{sec:supp:inference}

At each policy query, WAIM receives multi-view RGB observations, a task
instruction, and the robot's proprioceptive state. The embodiment identity
selects the corresponding action decoder. The shared video branch predicts future RGB and action-image latents from
the observations and instruction. Conditioned on shared visual features,
VLM features, and the embedded robot state, the selected decoder uses its
learned velocity field to generate $K$ consecutive numerical actions in the
robot's control space. These actions are temporally aligned with the
corresponding action-image frames. The execution interface receives the
decoder's numerical outputs.


\section{Real-world Setup}
\label{sec:supp:real}

\noindent\textbf{Real-world platforms and camera configurations.}
We evaluate our method on two robot platforms. The Franka platform has
a seven-joint arm with a gripper, an external camera positioned at the
front side of the workspace, and a wrist-mounted camera that provides
a close-up view of the gripper and objects. The AgiBot G2 has two arms,
each equipped with a gripper. A head-mounted camera captures the shared
workspace, and each wrist has an additional camera.
For WAIM, we train a single model jointly on both platforms. At
inference time, the robot identity selects the decoder that maps the
model output to commands in the corresponding robot's control space.
By contrast, we train the two baselines, $\pi_{0.5}$~\citep{pi05} and
FastWAM~\citep{fastwam}, separately for each robot embodiment.

\noindent\textbf{Tasks and success-rate calculation.}
In \emph{bowl stacking}, the robot grasps the bowls and nests them into
a stack. In \emph{water pouring}, it grasps the source container and
tilts it over the receiving container to transfer water. In \emph{table cleanup}, it collects the designated objects from the tabletop and
places them in the collection bin. We evaluate each method on $20$
trials for each task on each robot. We report the fraction of successful
trials for each of the six task--robot pairs. The average success rate gives
each pair equal weight, corresponding to $120$ trials per method.



\noindent\textbf{Rollouts and disturbance tests.}
Figure~\ref{fig:supp-real-world-results} shows representative rollouts and predicted action images across the three tasks on Franka and AgiBot G2, including wrist-view insets with gripper-tint predictions. The bottom two groups further illustrate closed-loop executions on AgiBot G2 under unseen visual disturbances (colored lighting and a patterned tablecloth) and physical disturbances (mid-execution object displacement), where WAIM continuously adapts its predicted action images to complete each task.

\noindent\textbf{Real-robot overlays.}
The viewer pairs RGB and action images by episode, camera, and frame
index. It resizes action images by nearest-neighbor interpolation and
uses a channelwise maximum to overlay one or more action images on the
selected RGB frame.


\section{Robustness of Action Image Prediction}
\label{sec:supp:robustness}

\paragraph{Perturbation protocol.}
For each of LIBERO, AgiBot, and Genie Sim, we randomly select two demonstration clips
and keep the language instruction fixed while perturbing only the primary
RGB observation. We use WAIM to predict future action-image sequences for
the first clip under 2D geometric perturbations (in-plane rotation and
translation) and for the second clip under exposure changes.

\begin{figure*}[p]
    \centering
    \includegraphics[width=\textwidth,height=0.92\textheight,keepaspectratio]{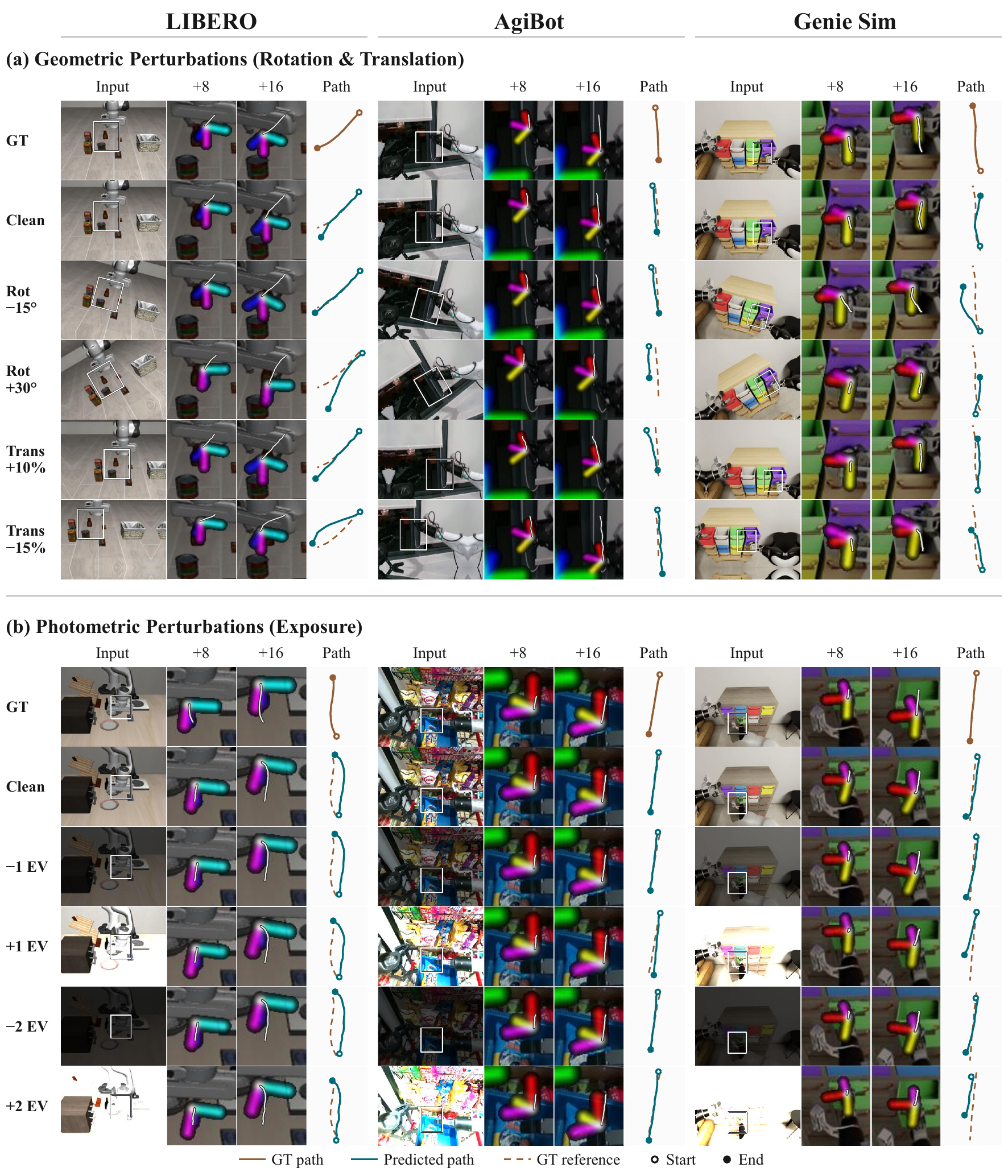}
    \caption{\textbf{Action-image predictions under visual perturbations.}
        The top panel rotates the input by $-15^\circ$ or $+30^\circ$, or
        shifts it right and down by $10\%$ of the image width and height
        or left and up by $15\%$. The bottom panel varies exposure.
        GT denotes ground truth and Clean denotes the unperturbed prediction.
        Open and filled circles mark the start and end of each path.}
    \label{fig:supp:robustness}
\end{figure*}

\noindent\textbf{Action images and extracted paths.}
Figure~\ref{fig:supp:robustness} overlays the predicted action images at
future steps $+8$ and $+16$ on the corresponding unperturbed RGB frames.
For geometric perturbations, WAIM predicts action images directly in the
perturbed image plane. We apply the inverse geometric transform to these
predictions before overlaying them within a common crop. To extract a
$16$-step path, we locate the common origin of the moving end effector's
three rendered axes in each predicted action image and connect the resulting
2D positions in temporal order. For the ground-truth path, we connect the
corresponding projected origins. We plot both paths at the same pixel scale
across all conditions for a given clip.

\noindent\textbf{Qualitative observations.}
Across the LIBERO, AgiBot, and Genie Sim examples in
Figure~\ref{fig:supp:robustness}, WAIM generates spatially coherent
action-image sequences under both geometric and photometric shifts.
Under a $-15^\circ$ rotation or a $+10\%$ translation, the predicted action images and extracted $16$-step paths closely match the clean predictions
and ground-truth references. Under larger framing shifts ($+30^\circ$
rotation or $-15\%$ translation), the predicted action images generally
preserve the direction of task motion, with local differences in path
curvature or endpoint position. Across exposure changes from $-2$ to $+2$
exposure stops (EV), the paths extracted from the predicted action image remain consistent in the examples
shown despite darkened shadows or washed-out highlights. These observations
suggest that WAIM uses scene and robot geometry when predicting action
images. They complement the camera and lighting results on LIBERO-Plus
(Table~1 of the main paper) and the RoboColiseum Robustness track score
(Table~3 of the main paper).

\section{Attention Visualization Details}
\label{sec:supp:attention}

\begin{figure*}[p]
    \centering
    \includegraphics[width=\textwidth,height=0.96\textheight,keepaspectratio]{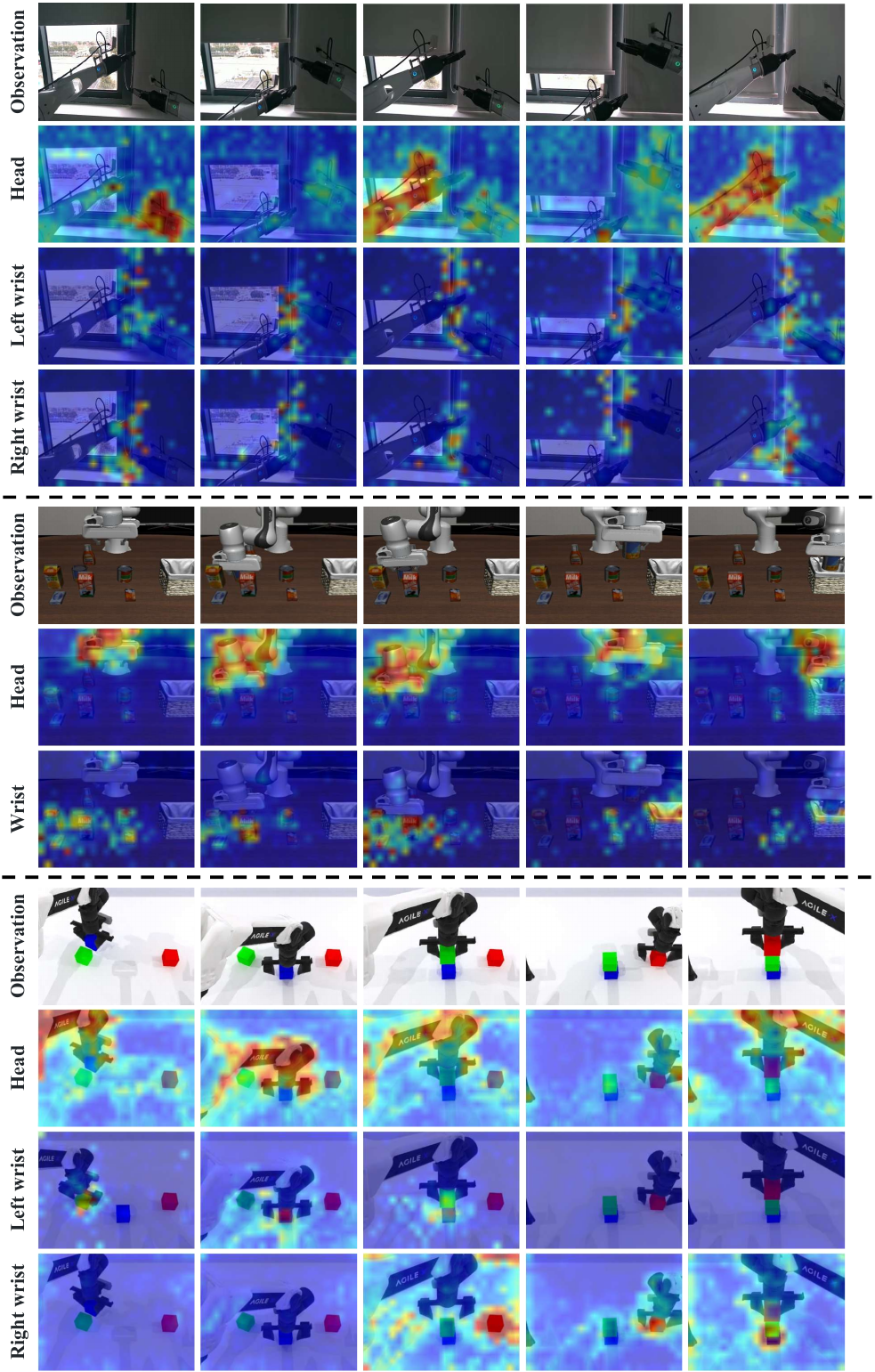}
    \caption{\textbf{Attention by query view.}
        From top to bottom, the groups show AgiBot, LIBERO, and RoboTwin.}
    \label{fig:supp:attention}
\end{figure*}

Complementing the comparison with OpenWAM-$\alpha$~\citep{openwam} in
Figure~6 of the main paper, Figure~\ref{fig:supp:attention} shows how
WAIM's action-image queries from different camera views attend to the
current main-camera observation. For AgiBot, LIBERO, and RoboTwin, the
five frames in each row are arranged in temporal order. For each
query view, we extract attention weights from its action-image tokens
to the main-camera observation tokens within a single Transformer layer
of the shared video branch. We average across attention heads and query
tokens and upsample the resulting spatial map onto the input RGB frame.

The heatmaps show how spatial attention varies with the query view.
External-camera queries primarily track the active manipulator and its
end effector as it moves through the workspace. Wrist-view action images
encode gripper state through background tint and omit pose axes
(Section~\ref{sec:supp:data}). Even so, their queries attend selectively
to interaction regions in the main-camera view. In LIBERO, wrist-view
attention shifts from tabletop objects during approach and grasping
toward the collection basket during placement. On the bimanual AgiBot
and RoboTwin platforms, left- and right-wrist queries highlight their
respective arms and nearby target objects. In RoboTwin, for example,
the maps distinguish the green and blue blocks from the red block.
This cross-view alignment suggests that the shared video branch grounds
gripper-state prediction in where each arm interacts with the scene.

\clearpage

\clearpage

\end{document}